\documentclass[10pt,twocolumn]{article}
\usepackage[a4paper,margin=0.75in,columnsep=0.25in]{geometry}
\usepackage[T1]{fontenc}
\usepackage[utf8]{inputenc}
\usepackage{times}
\usepackage{microtype}
\usepackage{graphicx}
\usepackage{booktabs}
\usepackage{amsmath}
\usepackage{siunitx}
\usepackage{xcolor}
\usepackage{tikz}
\usetikzlibrary{positioning,arrows.meta,fit}
\usepackage{caption}
\usepackage{subcaption}
\usepackage[hidelinks]{hyperref}
\title{\vspace{-1.2em}\textbf{LeBox: A Self-Resetting, Self-Scoring Task Board for\\Low-Cost Real-World Evaluation of Robot Manipulation Policies}\\[0.3em]
\large Design and Evaluation Protocol}
\author{Simon Cowling\\[0.2em]\normalsize fysical.ai, Odense, Denmark}
\date{\normalsize November 2026}

\begin{document}
\maketitle

\begin{abstract}
\noindent
Measuring the real-world success rate of any robot policy (including learned manipulation) requires many physical trials, and every trial ends with a person returning the scene to a start state (resetting the environment) and judging the outcome (scoring). For low-cost arms this human time, not robot time or compute, limits how many trials are run and therefore how much can be concluded from them. We present the design of \emph{LeBox}, an open task board for the LeRobot ecosystem and the SO-101 arm in which the environment resets and scores itself, completely independent of human interaction. The central idea is to build every manipulable element around the same serial bus servo that drives the arm, and to give that one servo three roles: with torque disabled it is a passive, back-drivable joint that the robot operates; its absolute encoder reports the element's state as ground truth for scoring; and with torque enabled it returns the element to any commanded or randomised start state. LeBox is modular: each element is a self-contained tile with its own servo, tiles interlock in any number and arrangement, and a single daisy-chained bus connects them. The first configuration is a 2$\times$2 block of four modules (a three-position knife switch, a rotary dial, a push--pull plunger and a linear slider), each carrying printed markings so that goals can be specified in language (``move the slider to 2.5''). The modules reuse the tile interface of Microsoft's BusyBox benchmark, so they interchange with existing BusyBox modules. To our knowledge, LeBox is the first open-source task board whose elements reset and score themselves with on-board actuation, requiring neither an operator nor a robot-executed reset policy. LeBox also does not require an operator or camera system to score the outcome. The same automatic reset removes the operator's reset work when recording teleoperated demonstrations. We describe the mechanical design, the electrical and software architecture, an evaluation protocol with continuous error metrics, and a validation plan. The parametric CAD source is released with the paper. \textbf{This is a design paper: the hardware build, software, testing and experimental results will be released in a subsequent version of this paper.}
\end{abstract}

\section{Introduction}

Learned manipulation policies are evaluated by running them. Simulation and offline metrics are useful during development, but the number that matters for a deployed policy is its success rate on the physical task, and that number is a binomial proportion estimated from a finite set of rollouts. The statistics are unforgiving. With 20 trials, the 95\% Wilson interval \cite{wilson1927} around an observed 70\% success rate runs from 48\% to 86\%. Distinguishing a 60\% policy from a 70\% policy with 80\% power at the 5\% level takes roughly 360 trials for each of them. Studies that sweep a design variable---number of demonstrations, random seed, architecture, lighting---multiply that requirement by the number of conditions.

Each of those trials needs two things that are usually done by a person: the scene must be returned to a state drawn from the intended initial distribution, and the outcome must be judged. AutoEval identifies exactly this operator time for running, resetting and scoring as the bottleneck of real-world evaluation \cite{autoeval}. The problem is sharpest at the low-cost end of the field. An SO-101 arm \cite{soarm} running LeRobot \cite{lerobot} is cheap enough to replicate many times on a desk, which makes parallel evaluation cells practical \cite{armnetbench}; but an operator still resets every scene by hand between rollouts, and automating that reset is named there as future work to remove the main remaining manual step \cite{armnetbench}.

Recent systems remove the operator by making the \emph{robot} reset the scene with a second, learned or planned policy \cite{autoeval,halter,revolve,enpire}. This is general, but it adds a learned component whose own failures must be detected, it consumes robot time, and it still needs a separate success detector. We take the complementary route and make the \emph{environment} do the work. For the restricted but useful class of articulated, single-degree-of-freedom fixtures, a reset is just a motion of the fixture's joint, and the most direct way to produce it is to put an actuator on that joint.

The observation behind LeBox is that the actuator already used throughout the SO-101---the Feetech STS3215 serial bus servo---is well suited to this. It is back-drivable when unpowered, which is the property that makes the SO-101 \emph{leader} arm usable as a teleoperation device; it contains a 12-bit absolute magnetic encoder; and it shares a daisy-chained bus protocol with the arm. A fixture built around one such servo can therefore be manipulated, measured and reset by a single component costing about as much as one robot joint.

Evaluation is not the only place the cost of resetting is paid. Collecting teleoperated demonstrations needs the same return to a start state between episodes, so a board that resets itself saves operator time during data collection as well as during evaluation (\S\ref{sec:control}).

To our knowledge this is the first openly released task board in which the fixtures themselves perform the reset: prior instrumented boards sense but do not actuate, and prior autonomous-evaluation systems reset with the robot (\S2).

\paragraph{Contributions.} This paper contributes:
\begin{itemize}\setlength\itemsep{0pt}
\item the \emph{servo-as-fixture} principle, in which one bus servo per degree of freedom serves as passive joint, state sensor and reset actuator (\S\ref{sec:principle});
\item a modular architecture in which each fixture is a self-contained, interchangeable tile on the BusyBox interface, joined mechanically by interlocks and electrically by one daisy-chained bus, so that boards of any size and composition are assembled from the same parts (\S\ref{sec:modular});
\item the mechanical design of the first four modules, generated from a parametric CAD script (\S\ref{sec:hardware});
\item an electrical and software architecture that keeps the task board independent of the robot under test (\S\ref{sec:control});
\item an evaluation protocol with language-specified goals and continuous error metrics, and a plan for validating the hardware (\S\ref{sec:protocol}).
\end{itemize}
We state plainly what is not contributed: the prototype, host software and experimental measurement are the second phase of the work (\S\ref{sec:roadmap}). Every quantitative statement about performance in this paper is a design value or a stated assumption, and \S\ref{sec:validation} lists the experiments that will test them.

\begin{figure}[t]
\centering
\includegraphics[width=\linewidth]{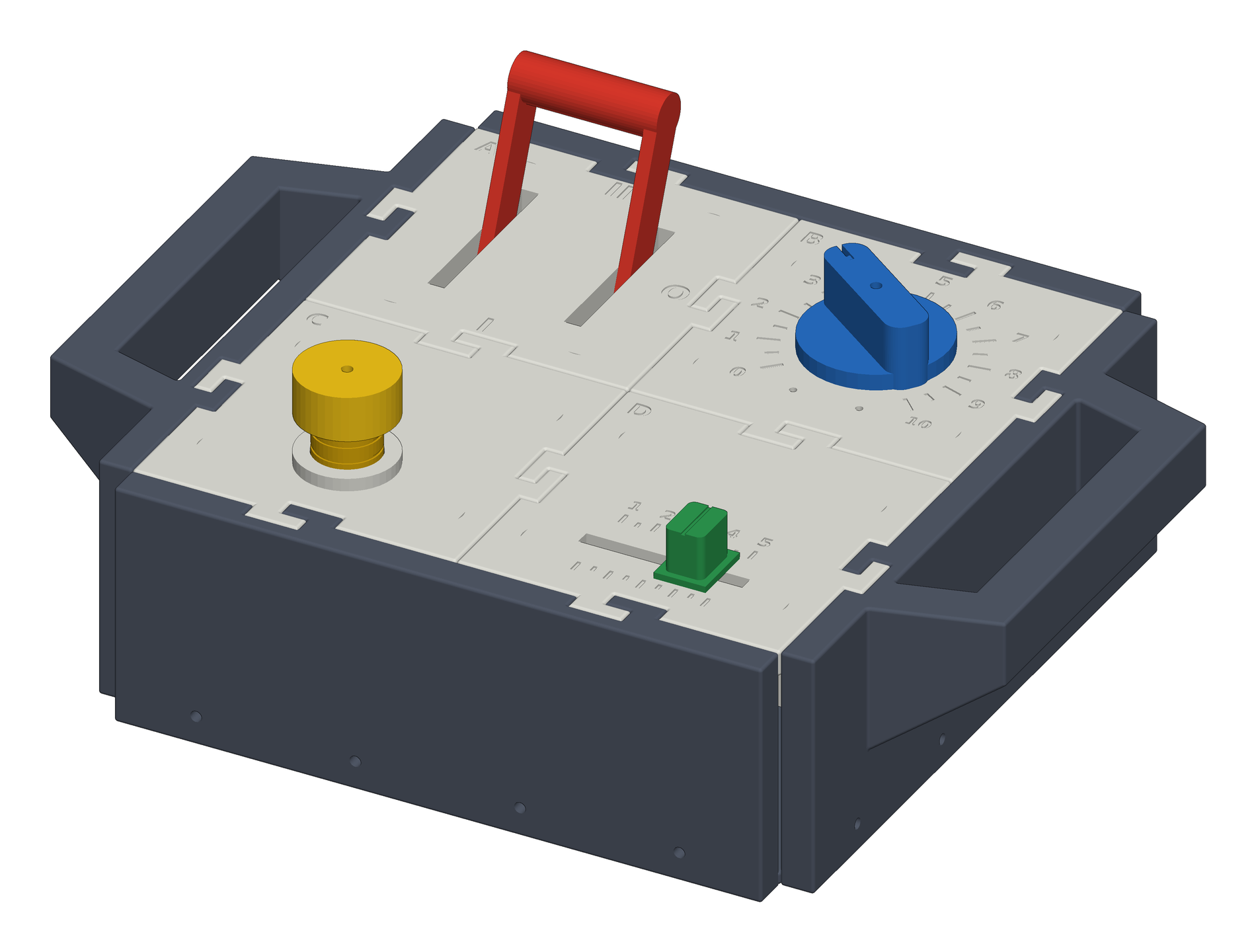}
\caption{CAD model of the 2$\times$2 LeBox in the BusyBox frame \cite{busybox}: knife switch (A, rear left), rotary dial (B, rear right), plunger (C, front left) and slider (D, front right). The dark side rails, handles and base trays are BusyBox parts (the rear rail has one added cable opening); the light tiles share the BusyBox interlock. Rendered from the released CAD; not yet built.}
\label{fig:iso}
\end{figure}

\section{Related Work}

\paragraph{Autonomous real-world evaluation.} AutoEval \cite{autoeval} runs policy evaluations around the clock using a learned success classifier and a learned reset policy, and deliberately avoids task-specific hardware resets in favour of generality. HALTER \cite{halter} plans resets over a library of learned atomic reset skills for long-horizon tasks; REVOLVE \cite{revolve} and ENPIRE \cite{enpire} configure automatic resets inside closed-loop data-collection and policy-improvement systems. Earlier, reset-free reinforcement learning studied learning a reset behaviour jointly with the task \cite{lnt}. These approaches reset with the robot. LeBox resets with the fixture, trading generality (it handles only actuated fixtures) for determinism, speed and the absence of any learned component in the measurement loop. The two are compatible: a LeBox can sit inside a scene whose free objects are reset by a learned policy.

\paragraph{Reproducible and low-cost benchmarks.} REPLAB \cite{replab} and FurnitureBench \cite{furniturebench} standardise hardware and procedure so that results transfer between sites, and ROBEL \cite{robel} showed that low-cost platforms designed for unattended operation can accumulate very large amounts of real-world experience. ArmnetBench \cite{armnetbench} evaluates policies on a farm of SO-101 cells under light supervision. LeBox targets the same low-cost setting and is intended as a fixture such cells can adopt.

\paragraph{Instrumented task boards.} Electronic task boards sense task events and score performance without a human judge. The Robothon task board and its successor, the Digital Robot Judge, detect key events with on-board circuitry and report results to a web dashboard \cite{robothon,drj}. SMaCK \cite{smack} is a set of sensorised puzzle boxes that report articulated state from potentiometers, including one coupled through a rack and pinion. BusyBox \cite{busybox} is a 3D-printable board of six interchangeable modules (buttons, switches, sliders, wires, a knob and a display) for studying affordance generalisation in vision-language-action models, with optional electronics for state logging. To our reading of the released bills of materials, the elements of these boards are sensed but not actuated, so placing the board in a chosen start state remains a task for an operator or for the robot (or a separate robot). LeBox adds the actuator. Because it adopts the BusyBox tile, LeBox modules can be mixed with BusyBox modules in one frame, and the affordance-generalisation methodology of \cite{busybox} (swapping and rotating modules) applies to them directly.

\section{The Servo-as-Fixture Principle}
\label{sec:principle}

A LeBox module exposes one mechanical degree of freedom with coordinate $q$. A single bus servo is rigidly coupled to that degree of freedom and is used in three modes.

\emph{Passive.} During a rollout the servo's torque is disabled. The robot moves the element against the friction of the unpowered gear train. The servo is still on the bus and its encoder is read continuously, so $q(t)$ is logged for the whole episode.

\emph{Sense.} At the end of the rollout, success is computed from $q$ alone. No camera, classifier or human is involved, and the measurement is made by the same sensor in every episode and at every site. The reading is that of the servo output, so it locates the element only to within the backlash of the servo's gear train and of the printed coupling. That backlash has not yet been measured (\S\ref{sec:validation}); for scale, each degree of play at the servo output is about \SI{0.2}{mm} at a rack. Until the hysteresis is characterised, the encoder reading should not be taken as the exact element position across a reversal of direction.

\emph{Reset.} Between rollouts the servo's torque is enabled and it drives the element to a start value $q_0$ drawn from a specified distribution, confirms arrival with its own encoder, and disables torque again.

Three properties of the design follow from keeping every element's travel below one revolution of the servo output. The encoder reading is absolute, so no homing is needed after power-up. State is known even if the element was moved while the host was disconnected. And a reset can never be ``lost'': the reset controller is a position loop on the same sensor that defines success.

\paragraph{Back-drive force.} The practical question for a low-cost arm is whether it can move an unpowered servo. If $\tau_b$ is the torque needed to back-drive the output shaft and $r$ is the effective lever arm at which the robot applies force, the required force is
\begin{equation}
F \approx \tau_b / r .
\label{eq:force}
\end{equation}
The designer controls both terms. The STS3215 is sold with 1/345, 1/191 and 1/147 gear ratios; the SO-101 follower uses 1/345 throughout, while the leader arm uses the lower ratios on the joints an operator moves most, precisely to reduce back-drive effort. LeBox specifies the 1/147 variant. The lever arm is set by the mechanism: \SI{66}{mm} for the switch handle, \SI{23}{mm} per finger for the dial grip, and the \SI{12}{mm} pinion pitch radius for the two rack-driven modules. For every \SI{0.01}{N.m} of back-drive torque, Eq.~\eqref{eq:force} therefore gives about \SI{0.15}{N} at the switch, \SI{0.22}{N} per finger at the dial and \SI{0.83}{N} at the slider and plunger. For the two rack-driven modules Eq.~\eqref{eq:force} is a lower bound. It counts only the servo's own friction and leaves out three things: sliding friction in the printed guides (the plunger rod in its collar, the slider carriage on the underside of the faceplate); the separating force between rack and pinion, which presses the rack against its guide; and the tendency of a short guide to bind when the robot pushes off-axis on a raised knob or cap. We have not measured $\tau_b$ for the 1/147 servo; doing so is the first validation experiment (\S\ref{sec:validation}), and the pinion size is the parameter we expect to revise.

\paragraph{Programmable feel.} Because the servo can also be run with a low torque limit, the same hardware could render detents, spring return or adjustable resistance in software, or cancel part of its own friction. This is outside the scope of the first build but is a reason to prefer a servo over a passive sensor plus a separate reset motor.

\section{Hardware Design}
\label{sec:hardware}

All geometry is produced by one CadQuery script from a table of parameters. The script reads the released BusyBox solid model \cite{busybox} and the STS3215 model from the SO-ARM100 repository \cite{soarm} at build time, so the interface and servo dimensions quoted below are taken from those files rather than assumed.

\subsection{Tile interface}

\begin{figure}[t]
\centering
\includegraphics[width=\linewidth]{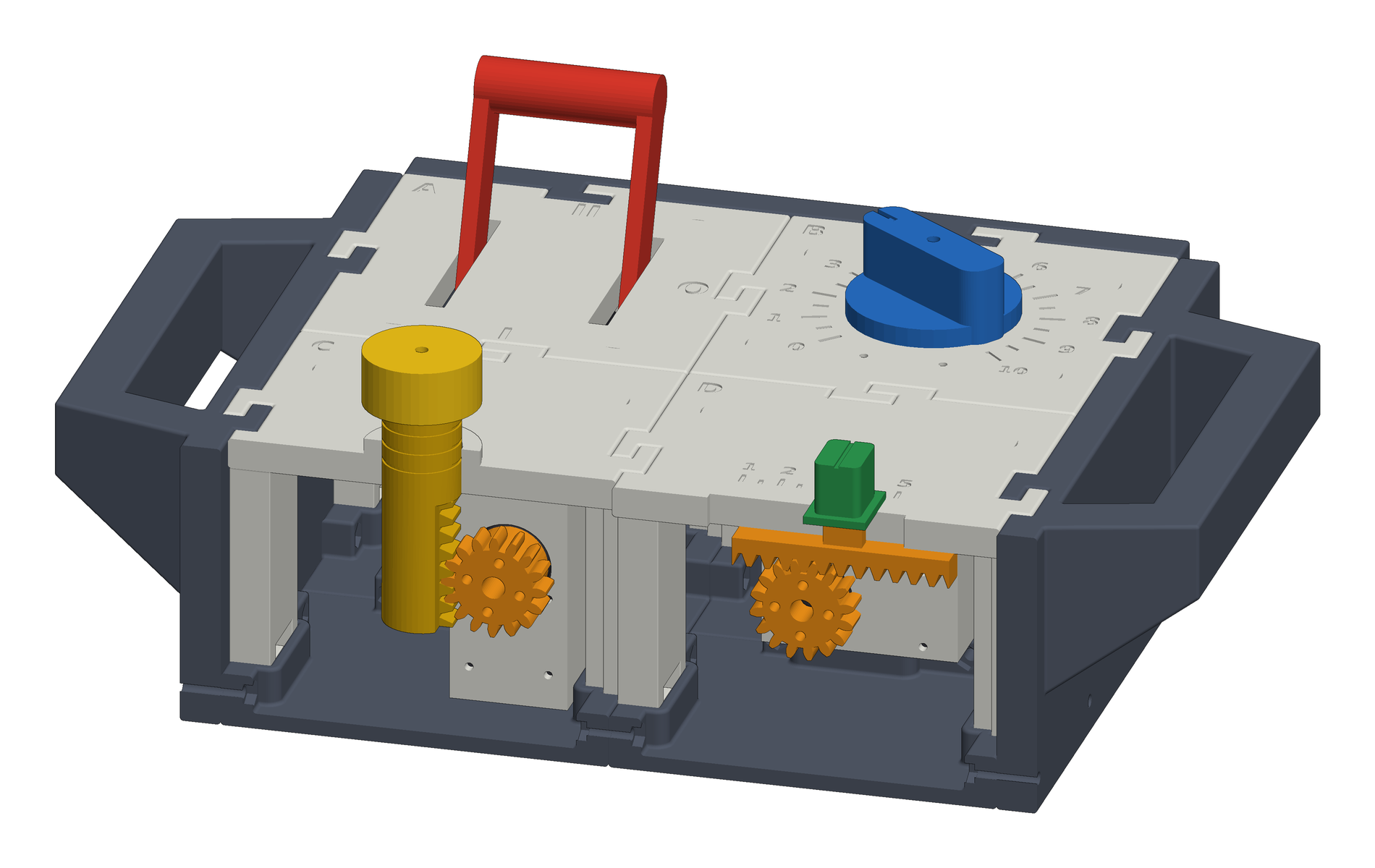}
\caption{The framed board with the front rail removed and the two front tiles sectioned through the plunger (left) and slider (right) drives. Each rack meshes with a pinion on its servo, which sits behind the printed cradle wall in the cavity between the faceplate and the BusyBox base tray.}
\label{fig:product}
\end{figure}

A BusyBox module is a faceplate on a \SI{100}{mm} grid with four hook-shaped legs, one at the middle of each side, that slide vertically into the legs of neighbouring modules. Measured from the released model, the faceplate is \SI{99.92}{mm} square and \SI{8}{mm} thick, the legs extend \SI{70}{mm} below its underside, and the legs' tabs bring the overall footprint to \SI{110.92}{mm}. A LeBox tile keeps the outer rim of the BusyBox faceplate (with its tabs and notches) and all four legs unchanged, and replaces only the central \SI{78.8}{mm} square. The blank LeBox tile has the same volume as the BusyBox blank module (\SI{150.1}{cm^3}) and neighbouring tiles mate with no overlap in the model. A 2$\times$2 LeBox uses the BusyBox frame: four base trays, two double-length side rails and two handles, unchanged except for a cable opening in the rear rail (\S\ref{sec:housing}) (Fig.~\ref{fig:iso}, Fig.~\ref{fig:product}). In the CAD model these parts enclose the four LeBox tiles without interference, giving an overall size of $295\times221\times75$~mm; the fit has not yet been checked by physical assembly.

The legs leave the cavity under adjacent tiles open to one another, so the servo bus cable runs from module to module below the faceplates.

\subsection{Servo carrier}

The STS3215 case measures $45.4\times24.8\times34.7$~mm with the output axis \SI{12.5}{mm} from the case centre and a horn on both sides (a driven horn and a free-running idler horn on the same axis). For the three modules with a horizontal servo axis, the tile carries a printed cradle: a \SI{2.5}{mm} wall that lies on the drive-side case face and takes the four M2 case screws, with a \SI{22}{mm} opening for the horn, and two ribs that box the servo in. The cradle is part of the tile print and hangs from the faceplate. For the dial, whose servo axis is vertical, the faceplate is locally thinned to a \SI{3}{mm} skin and the servo screws to its underside.

\begin{figure}[t]
\centering
\includegraphics[width=0.92\linewidth]{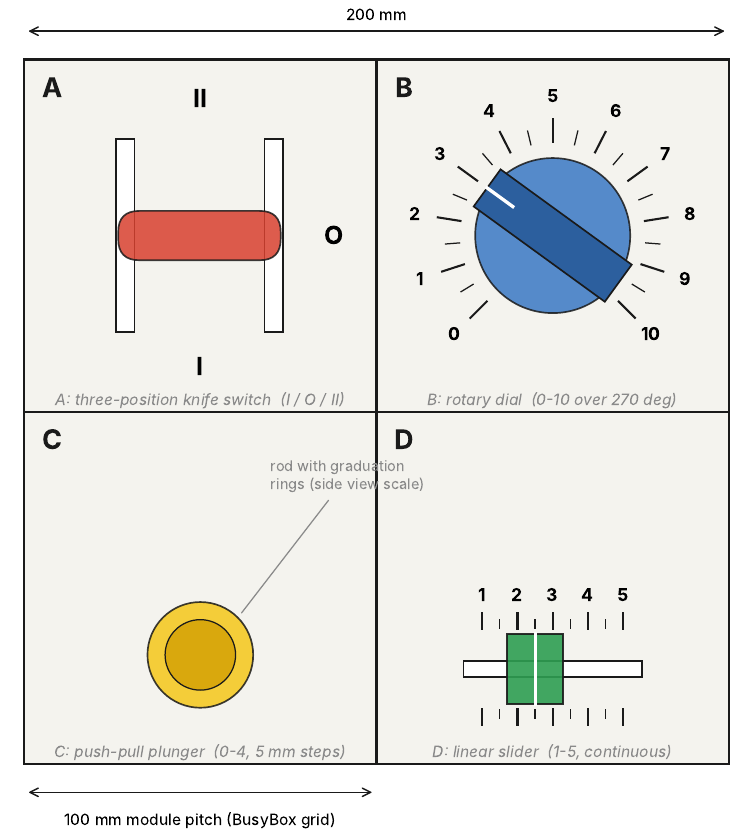}
\caption{Faceplate layout and markings. Each module has a letter for identification and its own symbol set, so that a spoken or written goal is unambiguous. All four elements are continuous; the markings define named targets.}
\label{fig:layout}
\end{figure}

\subsection{The four modules}

\begin{figure}[t]
\centering
\includegraphics[width=0.95\linewidth]{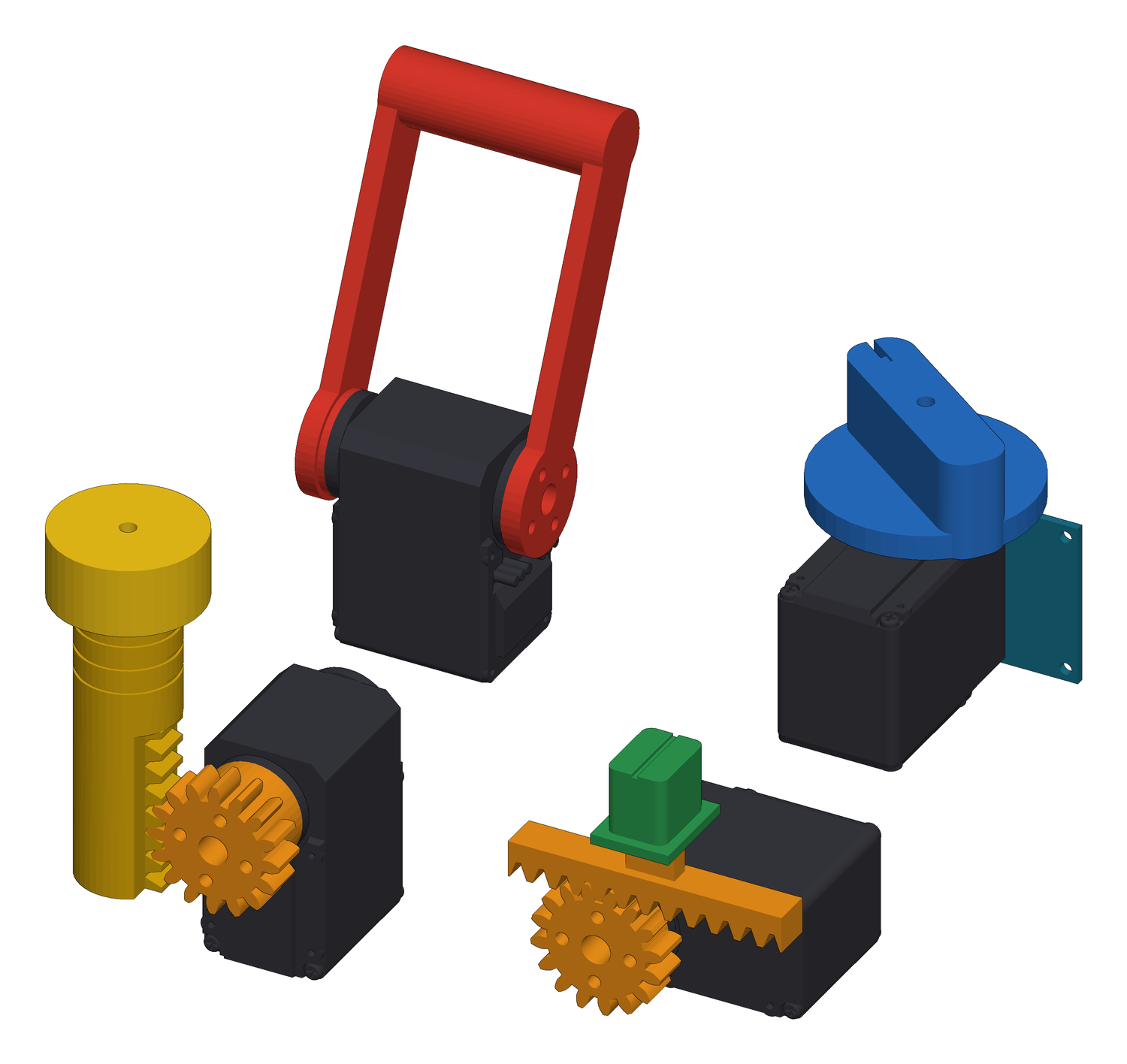}
\caption{The drives with the tiles hidden. Each element is coupled to one STS3215 servo: directly (switch, dial) or through a printed rack and pinion (plunger, slider).}
\label{fig:drives}
\end{figure}

\begin{figure*}[t]
\centering
\begin{subfigure}[b]{0.235\textwidth}\centering\includegraphics[height=3.6cm]{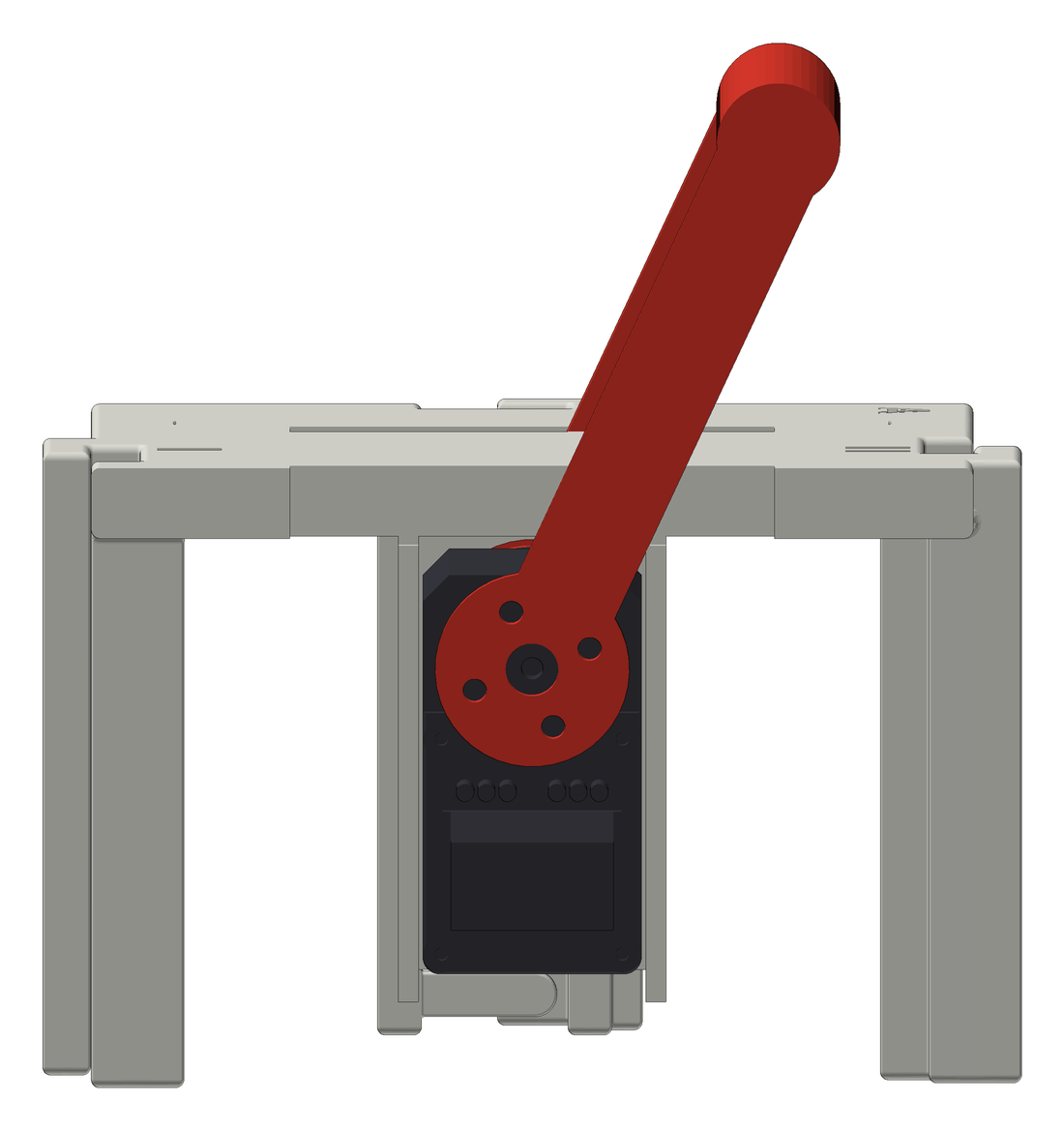}\caption{A: switch}\end{subfigure}\hfill
\begin{subfigure}[b]{0.265\textwidth}\centering\includegraphics[height=3.6cm]{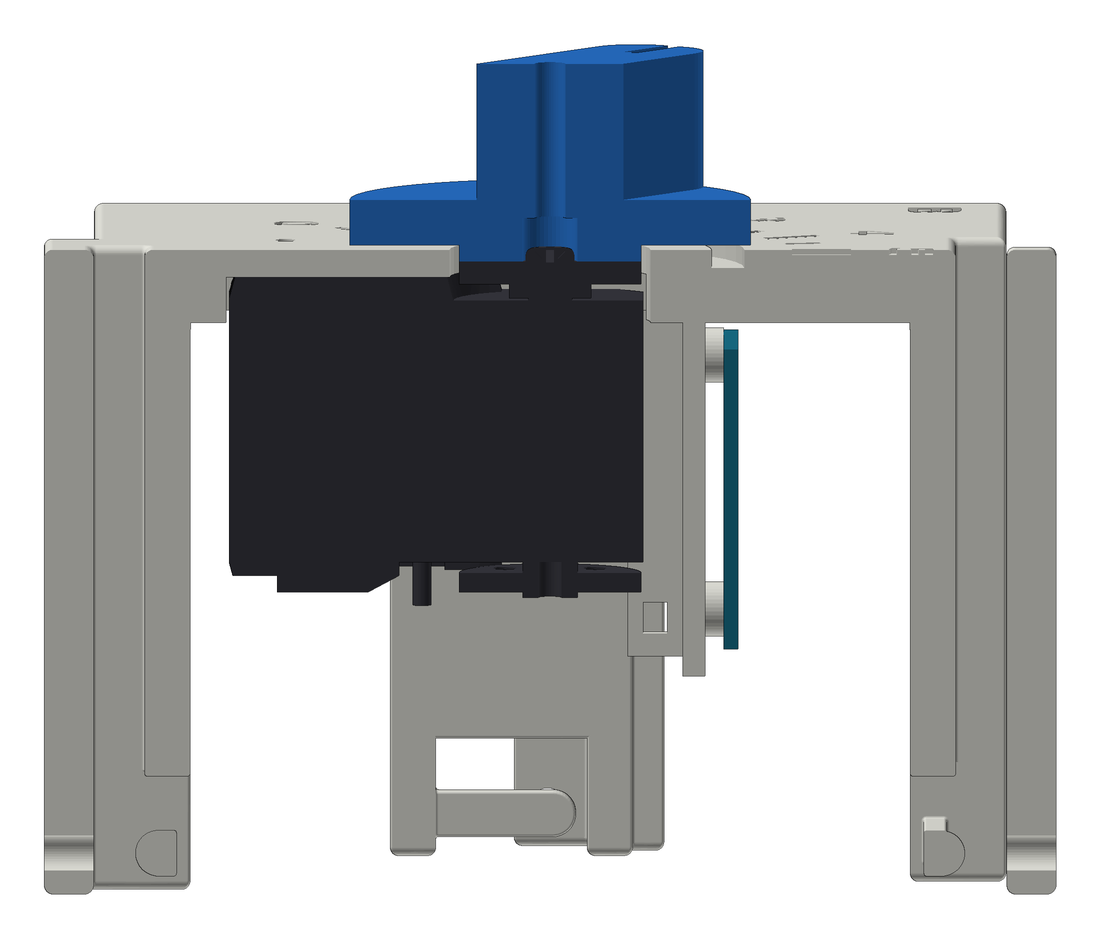}\caption{B: dial}\end{subfigure}\hfill
\begin{subfigure}[b]{0.20\textwidth}\centering\includegraphics[height=3.6cm]{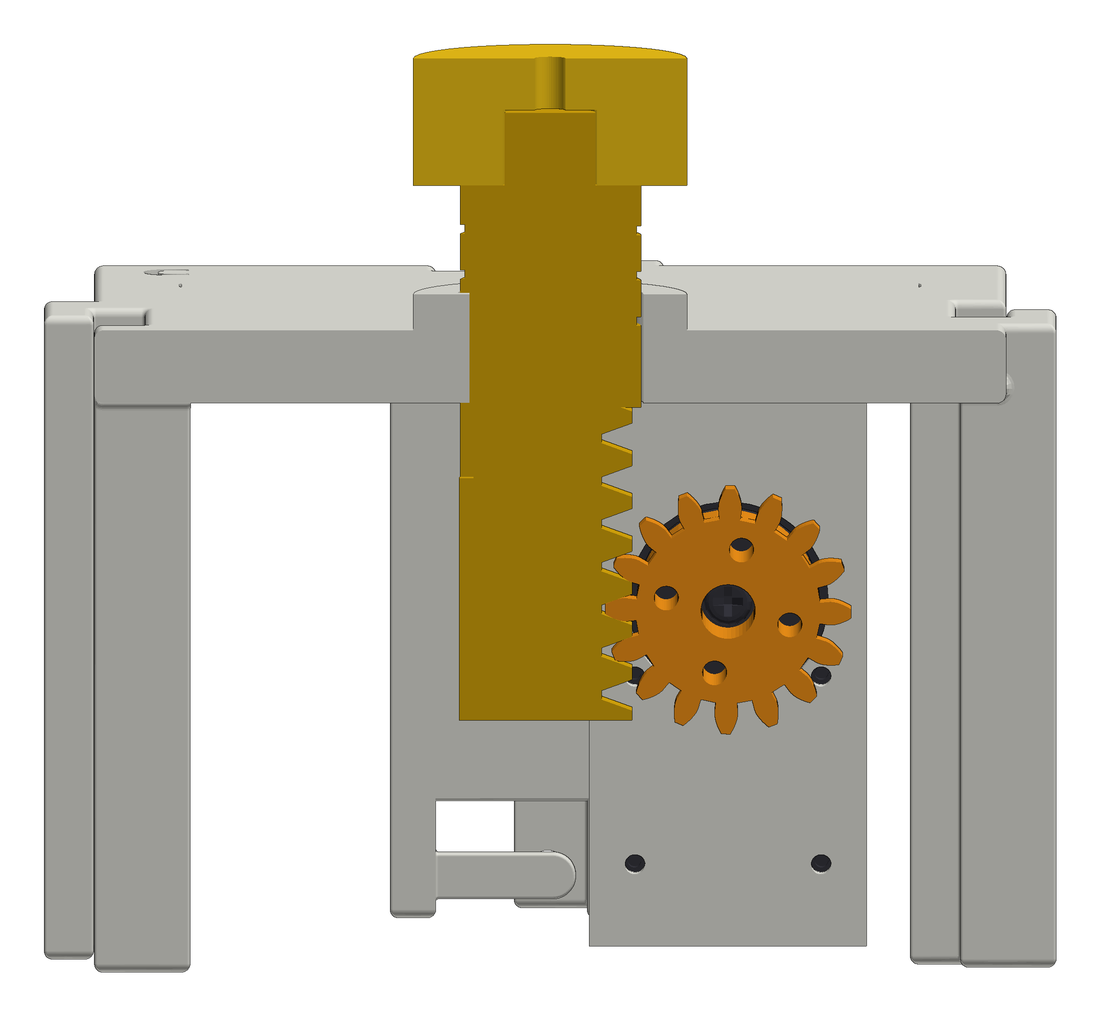}\caption{C: plunger}\end{subfigure}\hfill
\begin{subfigure}[b]{0.26\textwidth}\centering\includegraphics[height=3.6cm]{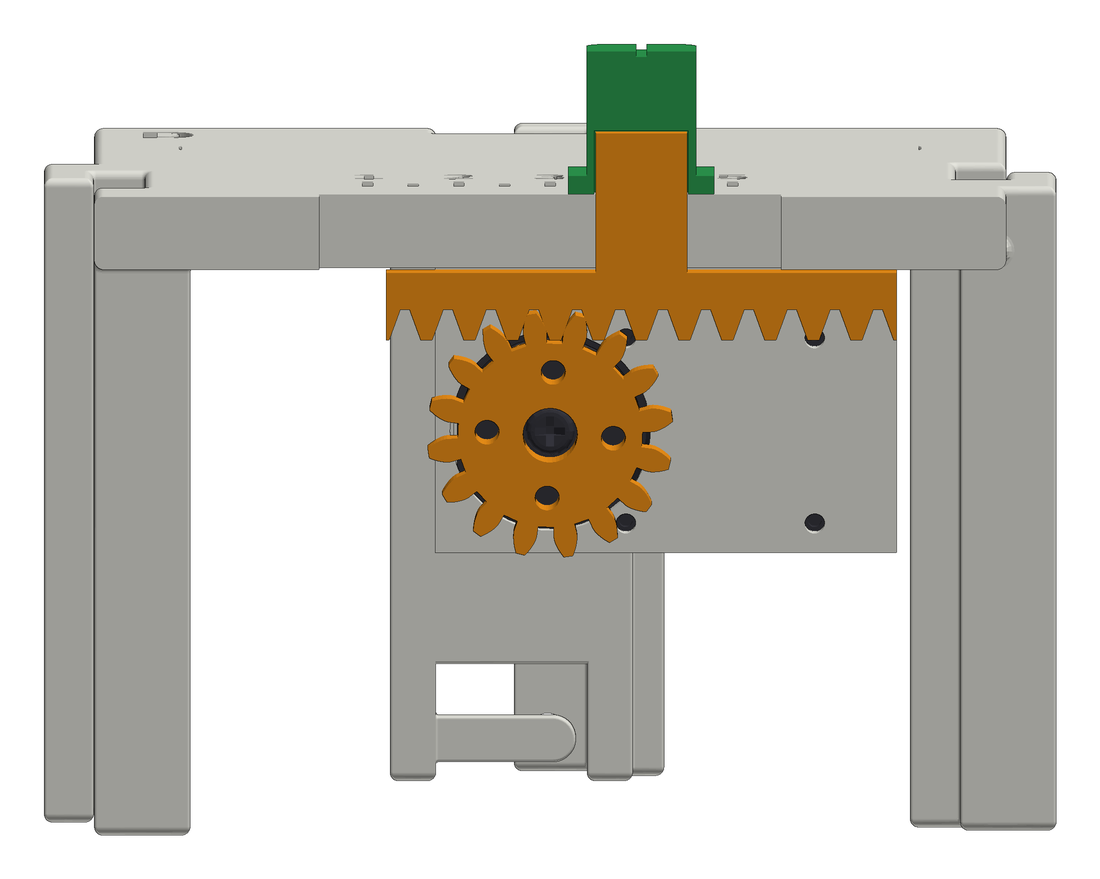}\caption{D: slider}\end{subfigure}
\caption{Sections through the four modules. (a) The switch handle bolts to both horns of the servo, whose case hangs below the axis. (b) The dial servo screws to a thinned region of the faceplate and the knob bolts to its horn. (c) The plunger's rack is cut into the rod. (d) The slider rack runs on the underside of the faceplate. The printed cradle that carries each horizontal servo is visible behind the pinions in (c) and (d). The plunger and slider are centred left-to-right on their tiles and offset toward the front edge by the amount their drives require.}
\label{fig:sections}
\end{figure*}

\begin{figure*}[p]
\centering
\includegraphics[width=0.49\textwidth]{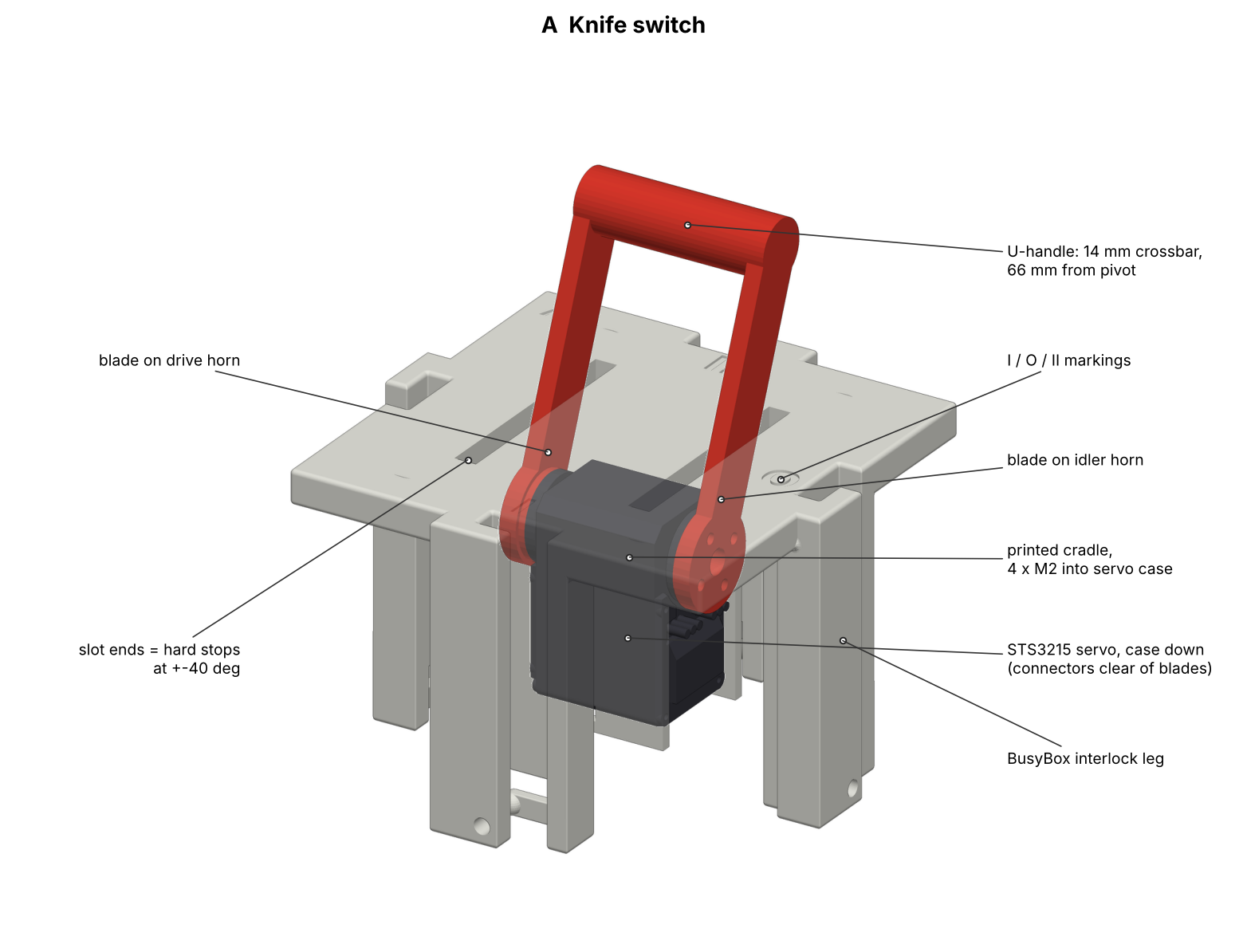}\hfill
\includegraphics[width=0.49\textwidth]{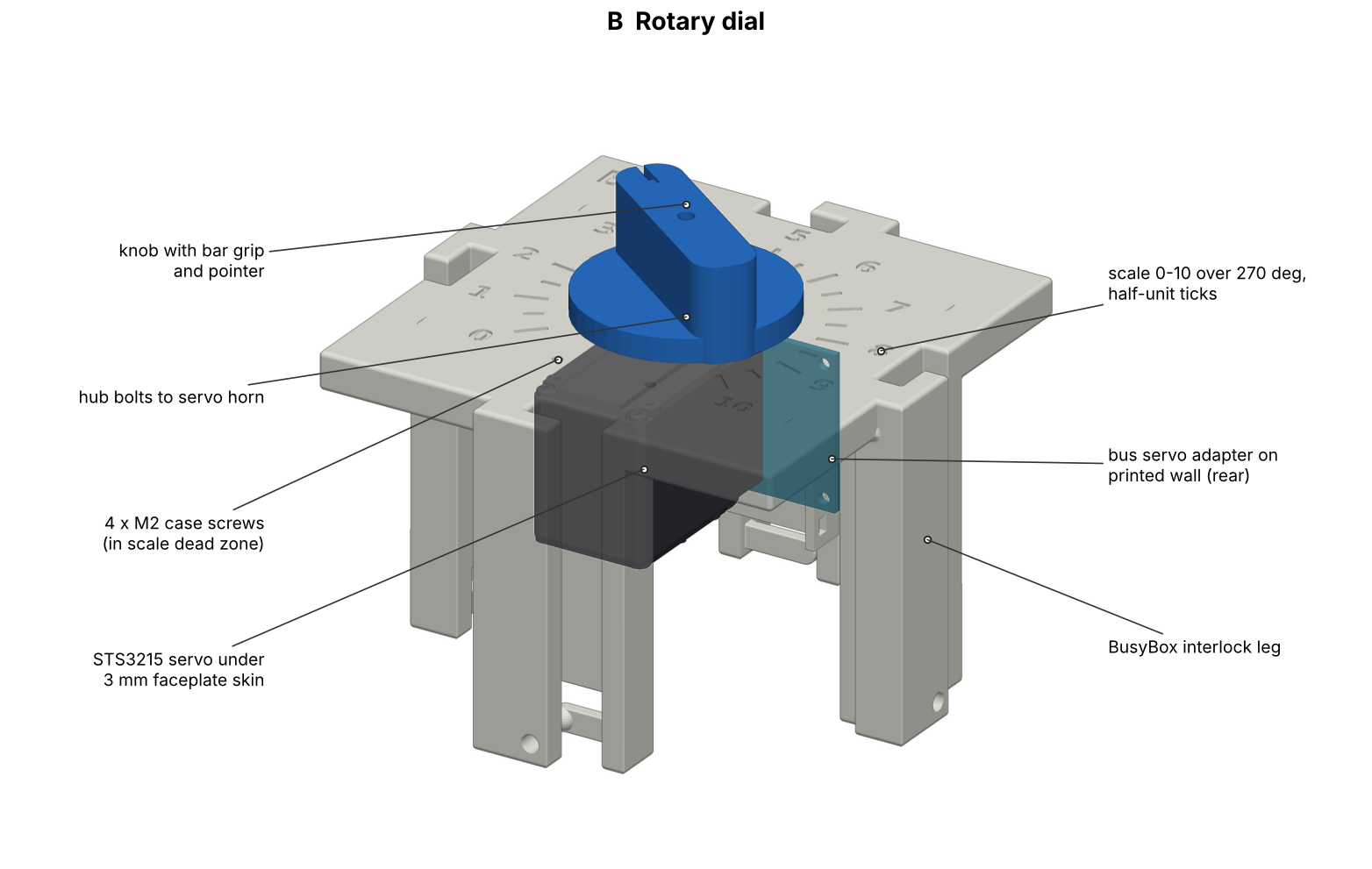}\\[0.5em]
\includegraphics[width=0.49\textwidth]{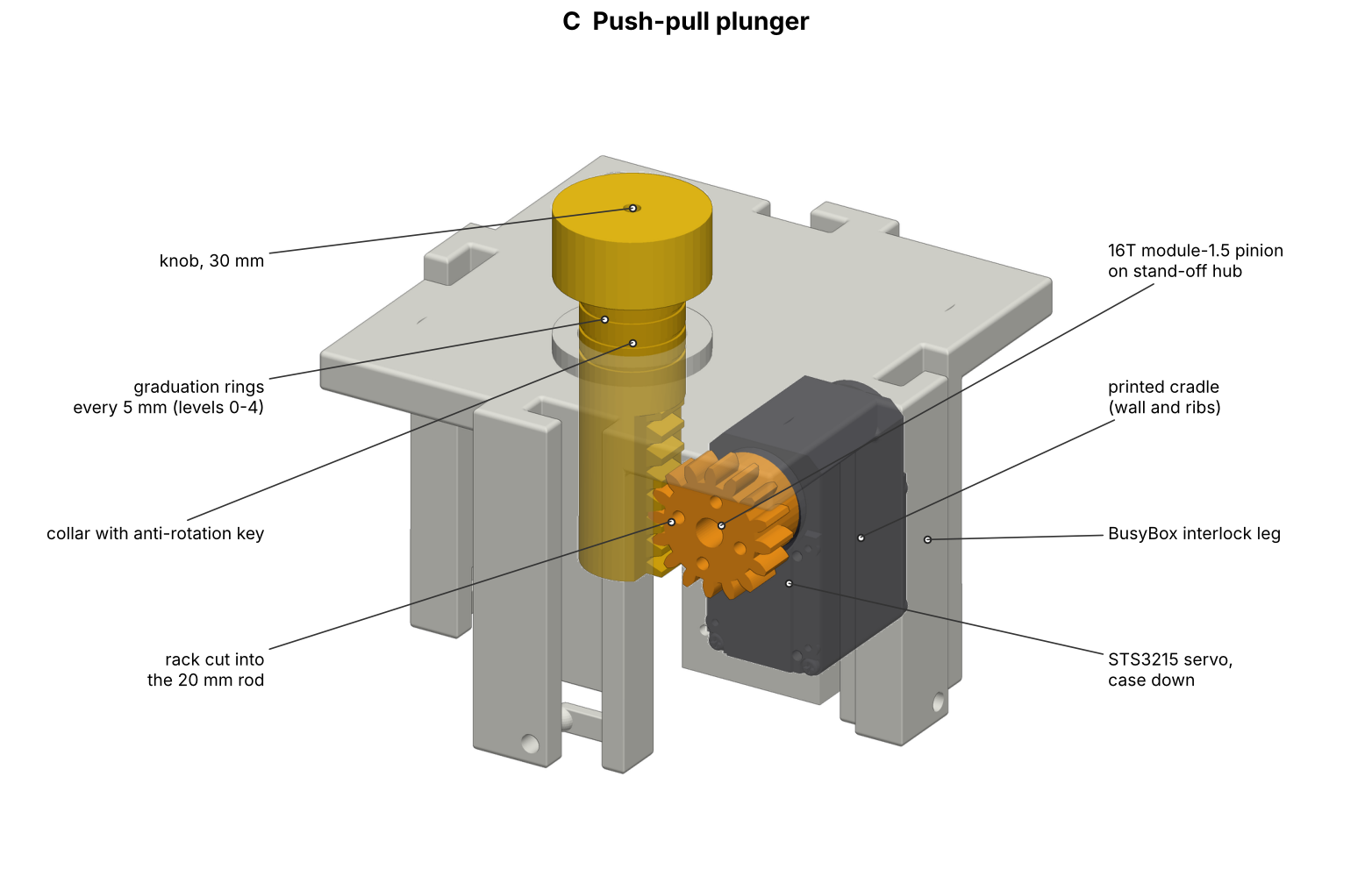}\hfill
\includegraphics[width=0.49\textwidth]{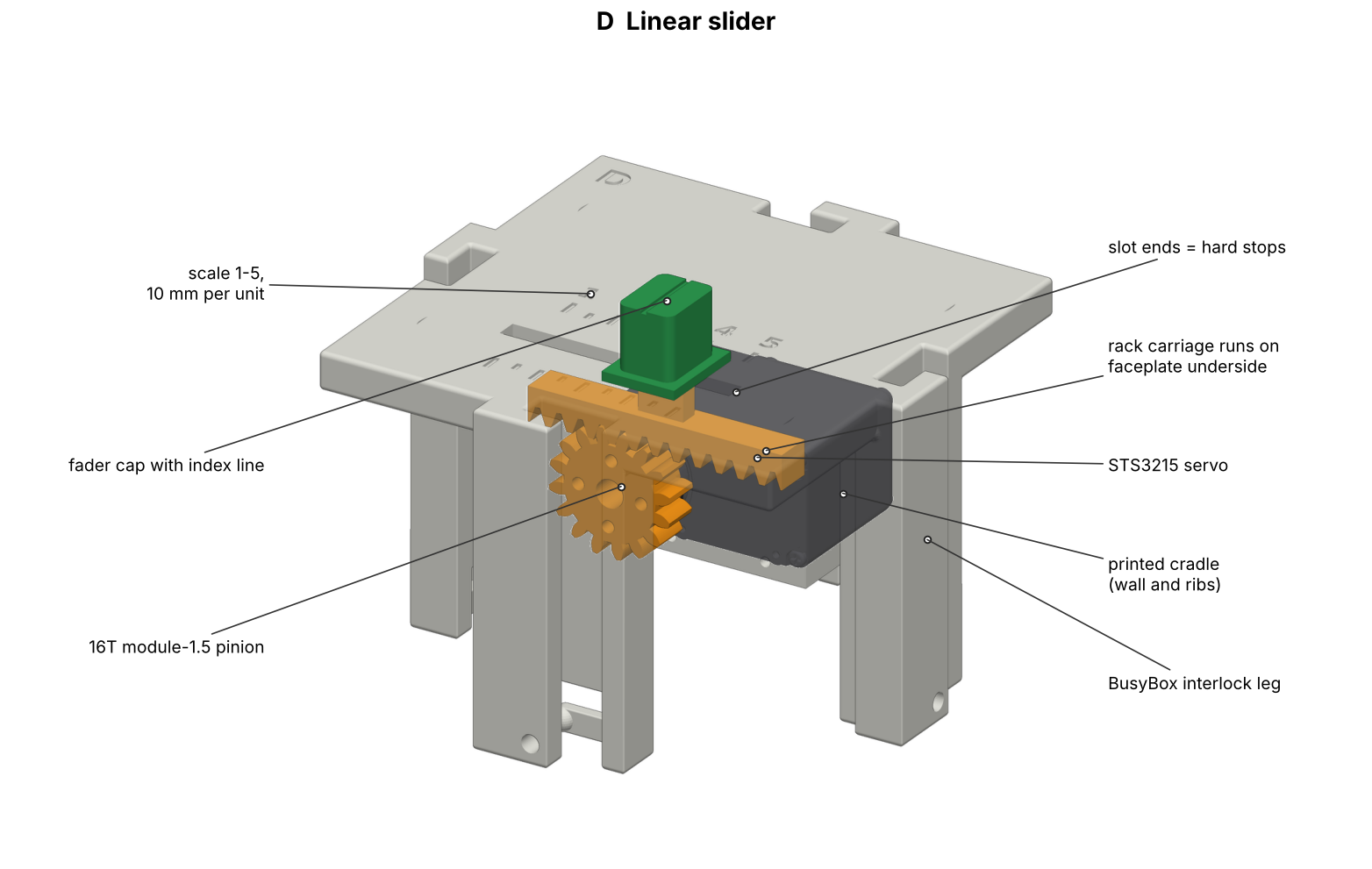}
\caption{See-through views of the four modules. The tile is drawn semi-transparent so that the servo and drive are visible in place.}
\label{fig:cutaways}
\end{figure*}

Table~\ref{tab:modules} summarises the modules; Fig.~\ref{fig:layout} shows the faceplates, Fig.~\ref{fig:drives} the drives, Fig.~\ref{fig:sections} a section through each module and Fig.~\ref{fig:cutaways} a labelled see-through view of each.

\paragraph{A: knife switch.} The switch is modelled on a double-pole knife switch rather than a toggle: a U-shaped handle whose two blades pass through slots in the faceplate and are joined above it by a \SI{14}{mm} crossbar \SI{46}{mm} long. The handle straddles the servo and bolts to both horns, so the servo's own bearings are the pivot. It throws front-to-back, toward and away from the robot, rather than side to side. The centre position is OFF and the two ends are ON, marked I (front), O and II (back). The slot ends are hard stops at $\pm\ang{40}$. The servo case points downward so that its connectors stay clear of the blades. The long handle makes this the easiest element to move and a natural target for both pushing and grasping.

\paragraph{B: rotary dial.} A \SI{44}{mm} knob with a raised bar grip and pointer is bolted directly to the servo horn. The scale runs 0--10 over \ang{270}, with half-unit ticks, so one unit is \ang{27}. A pin under the knob skirt runs in an arc groove in the faceplate, hidden beneath the knob; the ends of the groove are hard stops at 0 and 10, so the knob cannot be turned into the unmarked quarter of the circle.

\paragraph{C: plunger.} A \SI{20}{mm} rod with a \SI{30}{mm} knob slides vertically in a collar. A module-1.5 rack is cut into one side of the rod itself and meshes with a 16-tooth pinion on the servo horn. Travel is \SI{20}{mm}. The servo case points downward beside the rod, which lets the rod sit on the centre line of the tile, \SI{19}{mm} forward of centre. A key in the collar runs in a groove on the far side of the rod to prevent rotation; the closed end of that groove is the outward stop and the knob seating on the collar is the inward stop. Rings on the rod at \SI{5}{mm} intervals become visible as it is drawn out and define levels 0--4.

\paragraph{D: slider.} A fader cap rides in a slot and is carried by a rack that runs on the underside of the faceplate and meshes with the same pinion design. Travel is \SI{40}{mm} with a scale of 1--5 (\SI{10}{mm} per unit) and half-unit ticks on both sides of the slot. The slot is centred left-to-right and sits \SI{23}{mm} forward of the tile centre. That offset is set by the tile: a rack sweeps twice its stroke, so at \SI{40}{mm} travel it passes the interlock legs at the sides of the tile and must run clear of them.

\begin{table}[t]
\centering
\small
\setlength{\tabcolsep}{3.5pt}
\begin{tabular}{@{}lllll@{}}
\toprule
 & A switch & B dial & C plunger & D slider \\
\midrule
Motion & rotary & rotary & linear & linear \\
Travel & $\pm\ang{40}$ & \ang{270} & \SI{20}{mm} & \SI{40}{mm} \\
Servo travel & \ang{80} & \ang{270} & \ang{95} & \ang{191} \\
Coupling & direct & direct & rack & rack \\
Lever arm & \SI{66}{mm} & \SI{23}{mm} & \SI{12}{mm} & \SI{12}{mm} \\
Markings & I, O, II & 0--10 & 0--4 & 1--5 \\
Resolution & \SI{0.10}{mm}$^{*}$ & \ang{0.088} & \SI{0.018}{mm} & \SI{0.018}{mm} \\
\bottomrule
\end{tabular}
\caption{Module summary. Resolution is one encoder count (4096 per revolution) expressed at the element; $^{*}$at the switch crossbar. Gear backlash between element and encoder is not included and will be measured.}
\label{tab:modules}
\end{table}

\subsection{Markings and language grounding}

The markings exist for the policy, not for decoration. Vision-language-action policies are instructed in language, and a goal such as ``set the dial to 7'' or ``move the slider to 2.5'' is only meaningful if the scene shows what 7 and 2.5 are. Each module uses a different symbol set (I/O/II, 0--10, 0--4, 1--5) and carries an identifying letter, so that boards with several modules of one type can be addressed (``slider D''). Markings are debossed \SI{0.6}{mm} for multi-colour printing or paint filling, following the BusyBox practice of printed text inlays.

Because every element is mechanically continuous and the markings only name points on it, a single board supports three kinds of goal: marked values the policy saw in training, unmarked intermediate values (2.5), and relative goals (``two higher''). This gives a direct probe of whether a policy has learned to read the scale or has memorised a set of end poses.

\subsection{Modularity}
\label{sec:modular}

LeBox is a system of modules, not a fixed board; the 2$\times$2 described here is one configuration of it. Modularity is deliberate at four levels.

\emph{Mechanical.} Every module is a self-contained unit on the \SI{100}{mm} tile: one printed tile, one servo, and the moving parts that servo carries. Nothing in a module depends on its neighbours. Tiles interlock in any arrangement and any of the four orientations, so a board can be one module or an $m\times n$ grid, and its layout can be changed in minutes.

\emph{Electrical.} A module has a single connection, the three-wire servo bus, which daisy-chains from one module to the next. Adding a module adds one servo ID to the chain; no other wiring, sensor or controller is involved.

\emph{Software.} The host treats each module as a descriptor: its bus ID, its type, the mapping from encoder counts to marked units, its travel limits, tolerances and the language templates for its goals. The board is the list of descriptors found on the bus. Tasks, reset distributions and scoring are generated from that list, so the same software runs a single slider or a twelve-module board without modification.

\emph{Ecosystem.} Because the tile interface is BusyBox's, LeBox modules and BusyBox modules can be combined in one frame, and the BusyBox frame parts are used as they are apart from one cable opening. A new module type requires only a tile design that carries one servo and a descriptor; the four modules here are a starting set (\S\ref{sec:future}).

A practical consequence is that the board can be reconfigured to change what is being measured: several copies of one module to study precision on a single skill, a mix of types to study instruction grounding, or rearranged and rotated modules to study generalisation across layouts.

\subsection{Printing and bill of materials}

Tiles print faceplate-down, as BusyBox tiles do. The handle, knobs, rod, slider carriage and pinions are separate prints. The plunger collar is currently modelled as part of its tile and will be split off as a press-fit ring so that the tile keeps a flat print face. Electronics for a 2$\times$2 board are four STS3215 servos (7.4~V, 1/147 gear), one serial bus servo adapter \cite{waveshare} and a 7.4~V supply, which is within the input range the adapter's documentation gives for these servos. At current single-unit prices of about EUR~25 per servo and about EUR~10 for the adapter, the electronics come to roughly EUR~110 before the power supply and fasteners.

\section{Control Architecture}
\label{sec:control}

\subsection{A separate bus}

The bus protocol allows up to 253 servo IDs on one chain, so the four LeBox servos could share the arm's adapter. We specify a separate adapter and USB port for LeBox for four reasons. First, independence: the board is part of the environment, and its scoring should not depend on, or be visible to, the software stack of the policy under test; a separate device also works with arms that do not use Feetech servos. Second, the LeRobot SO-101 driver and its calibration file describe a six-motor arm, and a separate device leaves both untouched. Third, power: a reset moves several servos at once, and their supply should not sag the arm's. Fourth, timing: additional servos on the arm's bus lengthen every read cycle of its control loop. A shared-bus mode remains possible as a single-cable option.

\begin{figure}[t]
\centering
\begin{tikzpicture}[node distance=5mm and 7mm, font=\footnotesize,
  box/.style={draw, rounded corners=2pt, minimum height=7mm, minimum width=19mm, align=center, inner sep=2pt},
  arr/.style={-{Stealth[length=1.6mm]}, semithick}]
\node[box] (home) {robot to\\home pose};
\node[box, right=of home] (reset) {RESET\\torque on};
\node[box, right=of reset] (verify) {verify\\$|q-q_0|<\epsilon_r$};
\node[box, below=of verify] (passive) {PASSIVE\\torque off, log $q(t)$};
\node[box, left=of passive] (release) {RELEASE\\open gripper, lift};
\node[box, left=of release] (score) {SCORE and log\\from encoders};
\draw[arr] (home) -- (reset);
\draw[arr] (reset) -- (verify);
\draw[arr] (verify) -- node[right, font=\scriptsize]{goal issued} (passive);
\draw[arr] (passive) -- (release);
\draw[arr] (release) -- (score);
\draw[arr] (score) -- (home);
\draw[arr, dashed] (verify.north) to[bend right=35] node[above, font=\scriptsize]{retry / fault} (reset.north);
\end{tikzpicture}
\caption{Episode cycle. The board is torque-free whenever the policy is acting. The gripper is opened and the arm lifted clear before scoring, and the arm is at its home pose before the board resets.}
\label{fig:cycle}
\end{figure}
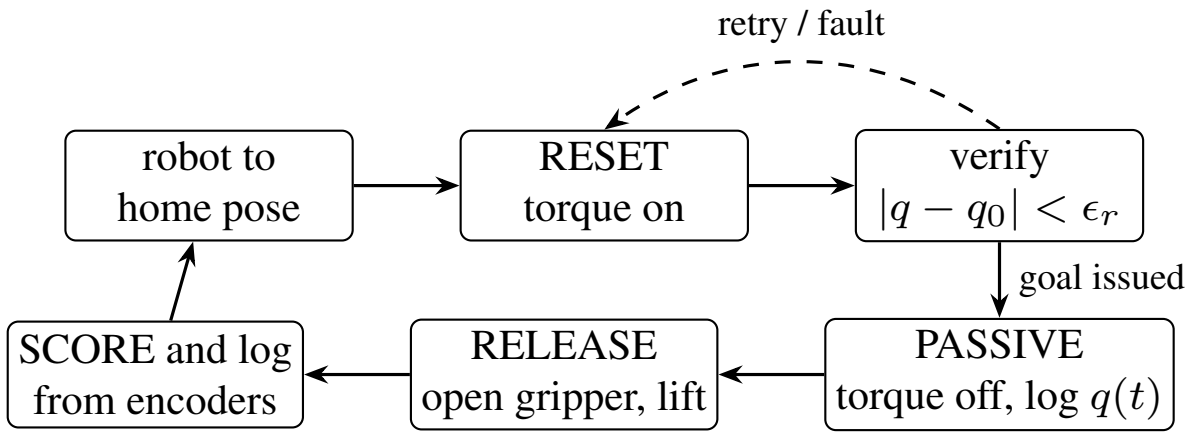

\subsection{Electronics housing and cable entry}
\label{sec:housing}

\begin{figure}[t]
\centering
\includegraphics[width=\linewidth]{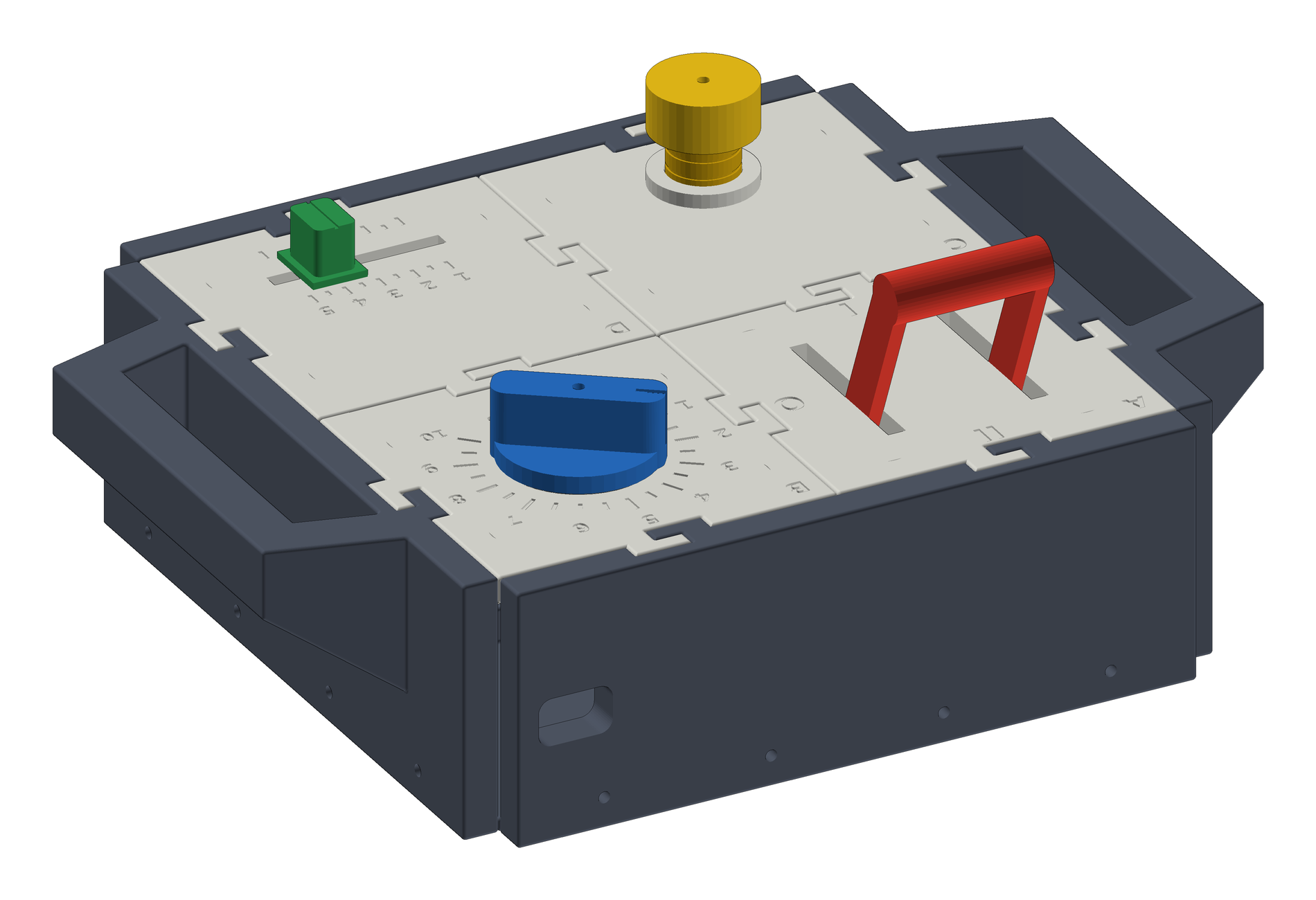}\\[0.4em]
\includegraphics[width=\linewidth]{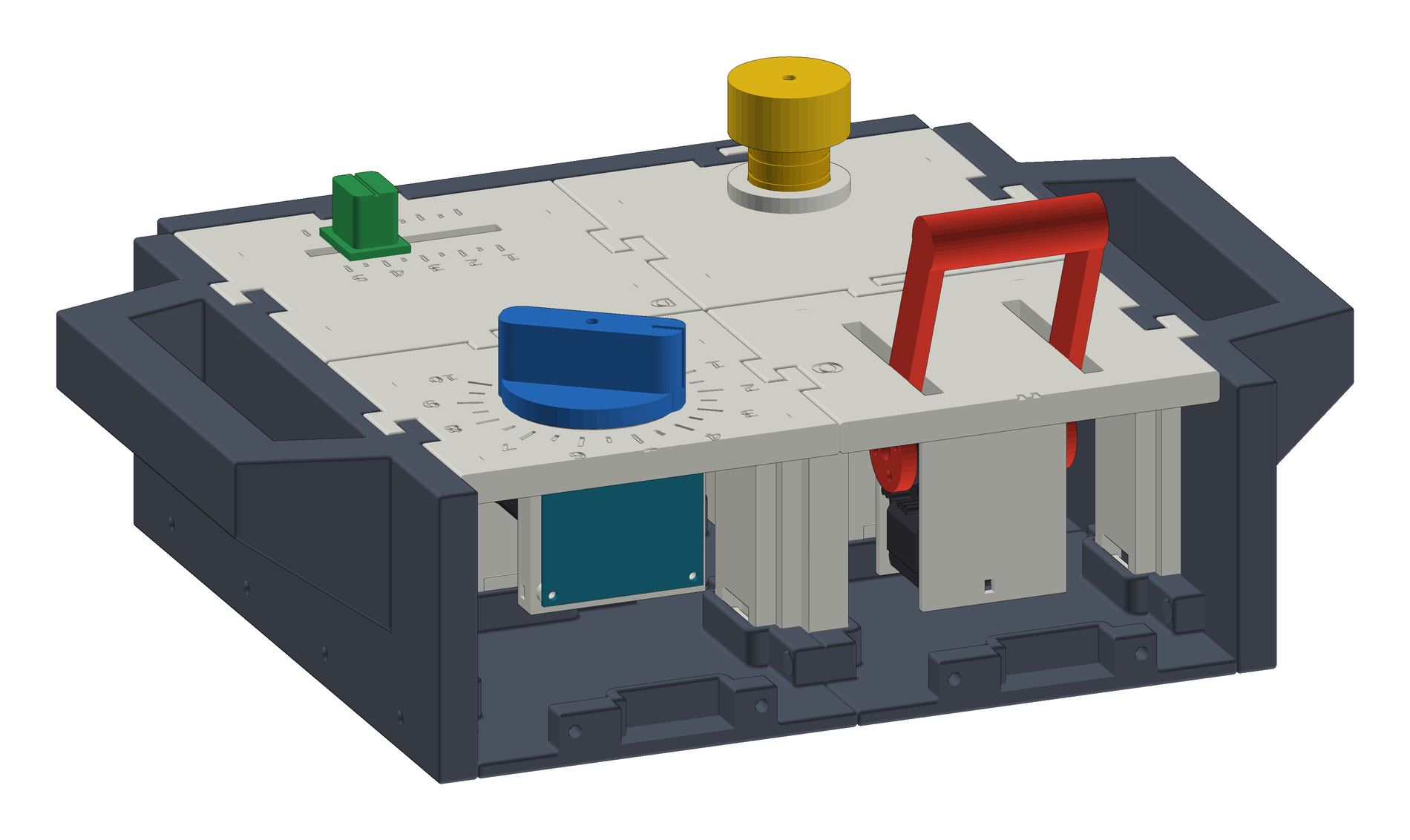}
\caption{Rear of the board. Top: the cable opening in the rear rail. Bottom: rear rail removed and the rear tiles cut back, showing the bus adapter board on its printed wall behind the dial servo.}
\label{fig:rear}
\end{figure}

The bus adapter is carried inside the frame. We use the Waveshare Bus Servo Adapter (A), a \SI{42}{mm}$\times$\SI{33}{mm} board with \SI{2.5}{mm} mounting holes on a $37\times28$~mm pattern, a USB-C port and a DC power jack \cite{waveshare}. The dial tile, whose servo leaves the most free volume beneath it, carries a printed wall that hangs from the faceplate behind the servo; the board screws to four stand-offs on the wall's rear face (Fig.~\ref{fig:rear}). A \SI{12}{mm} envelope in front of the board is kept clear of the tile and frame for connectors and plugs. The positions of the connectors on the board edge are not relied upon and will be confirmed on the part.

Only two cables leave the box, USB and power. The BusyBox side rails have no opening large enough for a plug, so the rear rail is replaced by a LeBox variant that is identical except for one $22\times14$~mm opening behind the dial tile, sized to pass a USB-C plug and a DC barrel plug. This is the only frame part that differs from BusyBox. Inside, the bus cable runs from the adapter to each servo in turn through the open cavity under the tiles; the printed servo cradles and the board wall have cable-tie holes so that the cable can be fixed clear of the racks and pinions.

\subsection{Board states}

The host runs a small state machine (Fig.~\ref{fig:cycle}). In \textsc{passive} all servos have torque disabled and positions are polled and logged. In \textsc{reset} torque is enabled with a conservative torque limit and speed, each servo is commanded to its start value, and arrival is confirmed within a tolerance $\epsilon_r$ before torque is disabled. The torque limit matters: at stall the servo can exert on the order of \SI{100}{N} through a \SI{12}{mm} pinion, far more than a printed mechanism or a small gripper should see. A reset that does not converge---because the arm is still holding the element, or something is jammed---is retried and then reported as a fault, using the servo's load feedback, and the episode is marked invalid rather than scored. An optional \textsc{hold} state keeps selected elements locked with torque on, which turns them into rigid distractors.

Two scripted robot motions follow the policy's turn, and they are the only robot motions in the cycle that are not produced by the policy under test. First, when the episode ends the gripper is commanded open and the arm lifts clear of the board. This comes before anything else moves: a gripper still closed on the switch handle or the plunger knob would otherwise drag the board, or break a printed part, as the arm retracts. Second, after scoring, the arm moves to a home pose that clears the board, and only then does the board reset. The board is clamped or otherwise fixed to the table so that neither the robot nor a reset can shift it.

\subsection{Software interface}

The host software described in this section is a specification; it will be written in phase 2 (\S\ref{sec:roadmap}) and none of it exists yet. LeBox is to be driven through the Feetech motor-bus driver that LeRobot already uses for the arm, addressed at the board's own port. On top of it we specify a thin environment interface: \texttt{reset(seed)} samples and applies a start state and a goal and returns the instruction string; \texttt{state()} returns the element coordinates in marked units; \texttt{score()} returns per-element error and the success flag. The board's state trajectory is written alongside each episode in the dataset so that it is available as privileged information for analysis, but it is never given to the policy.

The same cycle serves demonstration collection: the board presents a randomised start state and a goal to the teleoperator, verifies that the demonstration achieved it, labels the episode with the instruction automatically, and resets.

\section{Evaluation Protocol}
\label{sec:protocol}

\subsection{Tasks}

A task is a triple of target module, target value and tolerance, rendered into language by a template: ``flip switch A to II'', ``set the dial to 7'', ``pull the plunger out to 2'', ``move the slider to 2.5''. An episode proceeds as follows.
\begin{enumerate}\setlength\itemsep{0pt}
\item The arm is at its home pose, clear of the board.
\item The board resets every element to a start state $q_0 \sim \rho_0$ determined by the episode seed.
\item A goal is sampled with a minimum distance from the start value on the target element, and the instruction is issued.
\item The policy acts for at most $T_{\max}$ seconds or until it signals completion.
\item A scripted release follows: the gripper opens and the arm lifts clear of the board.
\item After a hold time $T_h$ the board is scored.
\end{enumerate}
The episode is a success if the target element is within tolerance of its goal \emph{and} every non-target element is within a side-effect tolerance of its start value. Proposed default tolerances, to be tuned on hardware, are a quarter of a marked unit for the dial (\ang{6.75}) and slider (\SI{2.5}{mm}), half a level for the plunger (\SI{2.5}{mm}) and \ang{10} for the switch.

Because start states and goals are functions of the seed, two policies can be evaluated on identical episode sequences, which permits paired comparison.

\subsection{Metrics}

The headline metric is success rate with its Wilson interval. The board also yields quantities that a human-scored binary outcome does not:
\begin{itemize}\setlength\itemsep{0pt}
\item \emph{final error} in physical units on the target element, a continuous outcome with far more information per trial than a pass/fail bit;
\item \emph{side-effect rate}, the fraction of episodes in which a non-target element was disturbed;
\item \emph{time to first success} and \emph{overshoot}, from the logged trajectory $q(t)$;
\item \emph{wrong-target rate}, where the policy moved an element other than the one instructed, separating grounding errors from control errors.
\end{itemize}

\subsection{Generalisation splits}

Three held-out conditions come at no extra hardware cost: unmarked intermediate targets, start states outside the range seen in demonstrations, and rearrangements of the modules within the frame as in BusyBox \cite{busybox}. A fourth, variation of the board's pose relative to the robot, currently requires moving the board by hand; automating it is the subject of \S\ref{sec:future}.

\subsection{Validation plan}
\label{sec:validation}

The following experiments are required before LeBox can be used as a measuring instrument.
\begin{enumerate}\setlength\itemsep{0pt}
\item \emph{Back-drive force.} Measure the force needed to move each element with a force gauge, for the 1/147 and 1/191 servos, and compare with what the SO-101 follower can apply in each grasp. Include pushes applied off-axis and with a downward component, to expose friction and binding in the printed guides. This decides the gear ratio and pinion size, and whether the guides need a low-friction liner or a different material.
\item \emph{Sensing accuracy.} Compare encoder-derived element position with an external measurement across the travel, including backlash on reversal.
\item \emph{Reset repeatability and time.} Distribution of reset error and duration over repeated resets from random states. We expect resets on the order of one to two seconds.
\item \emph{Endurance.} Wear of printed racks, pinions and the servo gear train over at least $10^4$ manipulate--reset cycles.
\item \emph{Agreement with human scoring.} Board score versus an operator's judgement on the same episodes.
\item \emph{Unattended operation.} Fault rate and intervention rate over long runs with a learned policy.
\item \emph{Robustness to rough handling.} Apply downward and sideways loads of the kind a mis-aimed policy produces to each element, and record deflection, damage and any shift in the relationship between encoder reading and element position.
\end{enumerate}

\section{Limitations}

LeBox covers articulated single-degree-of-freedom fixtures. It does not reset free objects, so it does not address pick-and-place, and it should be read as one part of an evaluation suite. The board's pose relative to the robot is fixed unless an operator moves it (\S\ref{sec:future}). The feel of an unpowered geared servo differs from that of a real switch or fader: there are no detents, and friction is that of a gear train; policies evaluated on LeBox are evaluated on LeBox's dynamics. The encoder measures the servo output, so gear backlash and compliance in printed parts lie between the measurement and the element. Printed gears wear. The design has not been assessed for rough handling: a policy that presses down on the dial, whose servo hangs from a \SI{3}{mm} region of the faceplate, or strikes the switch handle sideways, loads printed parts and the servo's bearings in directions the mechanisms are not designed for. The board resets itself but not the robot: a dropped arm, a thermal fault or a stuck gripper still needs a person, although such events are at least detected when a reset fails to converge. Finally, the design values in this paper are untested.

\section{Roadmap}
\label{sec:roadmap}

The work is organised in phases, and this paper reports the first.

\paragraph{Phase 1: design (this paper).} The servo-as-fixture principle, the modular architecture, the mechanical design of the first four modules with their frame, electronics housing and cable entry, the specification of the control cycle and software interface, and the evaluation protocol. The deliverables are this paper and the released CAD.

\paragraph{Phase 2: software, build and test.} Three strands run together. \emph{Software:} the host code is written against the specification in \S\ref{sec:control}: the reset, passive and scoring state machine with torque-limited resets and fault handling; the module descriptors and bus discovery; the environment interface; task and instruction generation; and logging of board state alongside each episode in LeRobot datasets. \emph{Build:} the parts are printed and the board assembled, wired and calibrated, and the design is revised where the build requires it; if the printed guides bind, low-friction liners or a different rack material are the planned remedies. \emph{Test:} the validation experiments of \S\ref{sec:validation} are run on the built board with an SO-101, followed by an end-to-end case study in which two standard imitation-learning policies are trained on teleoperated LeBox demonstrations and compared over several hundred unattended trials, to test the statistical argument of \S1 on real policy data. The code will be released under the same open-source licence as the hardware, and phase 2 will be reported as a new version of this paper with \emph{Build} and \emph{Results} sections.

\paragraph{Phase 3: extension.} The items in \S\ref{sec:future}, beginning with automatic board pose randomisation.

\section{Future Work}
\label{sec:future}

\paragraph{Automatic board pose randomisation.} LeBox as described resets the state of its elements but sits at a fixed pose in front of the robot, so every episode presents the same geometry. A policy can then succeed by replaying end-effector poses rather than by locating the element it was asked to move. Varying the board's position and orientation between episodes is the standard remedy, and today it is done by hand. The next stage of this work is a motorised stand that carries the board and moves it in three degrees of freedom: rotation about the vertical ($Z$) axis and translation along the two horizontal axes ($X$ and $Y$). The stand will be driven from the same bus and by the same reset cycle as the board, so that board pose becomes part of the seeded start state $q_0$: it is sampled, commanded, verified by encoder and logged with every episode exactly as the element states are. This extends automatic reset from the state of the fixtures to the layout of the scene, and gives both training-data collection and evaluation a controlled, repeatable axis of spatial generalisation: demonstrations can be collected over a specified distribution of poses, and policies can be tested on poses inside and outside that distribution without an operator.

\paragraph{Further modules.} The servo-as-fixture principle applies to any single-degree-of-freedom fixture. Candidates include a push button with programmable travel, a hinged door or lid, a drawer, and a latch, each on the same tile interface.

\paragraph{Programmable feel.} As noted in \S\ref{sec:principle}, running the servo at a low torque limit would allow detents, spring return and adjustable resistance to be rendered in software, so that one module could present several mechanical behaviours behind the same appearance.

\section{Conclusion}

Placing the arm's own servo inside each task fixture turns reset and scoring from human work into two bus commands. LeBox packages that idea as open, interchangeable modules on a tile interface that already has users: the four modules presented here cost about as much as four robot joints, and further modules and larger boards are added without changing the frame, the wiring scheme or the software. The next step is phase 2 (\S\ref{sec:roadmap}): writing the host software, building the board and running the validation plan of \S\ref{sec:validation}. The next version of this paper will add two sections, \emph{Build} (print settings, as-built bill of materials, assembly and calibration, and deviations from this design) and \emph{Results} (the validation experiments and a policy case study), and will release the software.

\section*{Availability}
The parametric CAD script, exported STEP files for all printed parts, and the figure-generation code are provided as ancillary files with this paper; running the script regenerates the STL files and the full assembly models, which are omitted to keep the submission small. The host software will be released with phase 2. LeBox is open source and will remain so: the design files, software and documentation are released under the MIT licence. It builds on the BusyBox design (MIT licence, \copyright\ Microsoft Corporation) and the SO-ARM100 servo model (Apache-2.0, TheRobotStudio); both licence texts are included with the files. LeBox is an independent project and is not affiliated with Hugging Face or Microsoft.

\section*{Acknowledgements}
The author conceived the original design, reviewed and edited all content and is responsible for it. An AI assistant (Claude, Anthropic) was used to assist with the CAD script and to help draft this manuscript.


\begin{thebibliography}{99}\small\setlength\itemsep{1pt}

\bibitem{wilson1927} E.~B. Wilson. Probable inference, the law of succession, and statistical inference. \emph{Journal of the American Statistical Association}, 22(158):209--212, 1927.

\bibitem{autoeval} Z.~Zhou, P.~Atreya, Y.~L. Tan, K.~Pertsch, and S.~Levine. AutoEval: Autonomous evaluation of generalist robot manipulation policies in the real world. arXiv:2503.24278, 2025.

\bibitem{soarm} TheRobotStudio. SO-ARM100: Standard Open SO-100 \& SO-101 Arms. \url{https://github.com/TheRobotStudio/SO-ARM100}.

\bibitem{lerobot} R.~Cadene et al. LeRobot: State-of-the-art machine learning for real-world robotics in Pytorch. \url{https://github.com/huggingface/lerobot}, 2024.

\bibitem{armnetbench} P.~Selvaraj, L.~Uttini, and V.~Kuosmanen. ArmnetBench v0.1: Parallel real-world evaluation of manipulation policies on a low-cost arm farm. arXiv:2607.24481, 2026.

\bibitem{halter} J.~Jiang, Y.~Yang, X.~Jiang, G.~Bertasius, D.~J. Szafir, and R.~Lioutikov. From rollout to reset: A graph-based harness for autonomous long-horizon manipulation evaluation. arXiv:2609.19413, 2026.

\bibitem{revolve} H.~Liu, Q.~Li, Y.~Ding, J.~Wen, K.~Ren, Y.~Ma, T.~Jian, Z.~Wang, Z.~Yu, X.~Li, and Z.~Song. REVOLVE: An automated closed-loop framework for evolving robot manipulation with minimal human intervention. arXiv:2609.14633, 2026.

\bibitem{enpire} W.~Xiao et al. ENPIRE: Agentic robot policy self-improvement in the real world. arXiv:2606.19980, 2026.

\bibitem{lnt} B.~Eysenbach, S.~Gu, J.~Ibarz, and S.~Levine. Leave no trace: Learning to reset for safe and autonomous reinforcement learning. arXiv:1711.06782, 2017.

\bibitem{replab} B.~Yang, J.~Zhang, V.~Pong, S.~Levine, and D.~Jayaraman. REPLAB: A reproducible low-cost arm benchmark platform for robotic learning. arXiv:1905.07447, 2019.

\bibitem{furniturebench} M.~Heo, Y.~Lee, D.~Lee, and J.~J. Lim. FurnitureBench: Reproducible real-world benchmark for long-horizon complex manipulation. arXiv:2305.12821, 2023.

\bibitem{robel} M.~Ahn, H.~Zhu, K.~Hartikainen, H.~Ponte, A.~Gupta, S.~Levine, and V.~Kumar. ROBEL: Robotics benchmarks for learning with low-cost robots. In \emph{Conference on Robot Learning}, PMLR 100:1300--1313, 2020. arXiv:1909.11639.

\bibitem{robothon} P.~So, J.~Wittmann, P.~Ruhkamp, A.~Sarabakha, and S.~Haddadin. Towards remote robotic competitions: An internet-connected task board and dashboard. arXiv:2201.09565, 2022.

\bibitem{drj} P.~So, A.~Sarabakha, F.~Wu, U.~Culha, F.~J. Abu-Dakka, and S.~Haddadin. Digital Robot Judge: Building a task-centric performance database of real-world manipulation with electronic task boards. \emph{IEEE Robotics \& Automation Magazine}, 31(4):32--44, 2024. doi:10.1109/MRA.2023.3336473.

\bibitem{smack} B.~Abbatematteo, C.~Robbins, K.~Sherry, J.~Mokkamakkul, E.~Rosen, S.~Thompson, M.~Stein, and G.~Konidaris. Sensorized Manipulation Challenge Kit for benchmarking robotic manipulation. Brown University. \url{https://cs.brown.edu/people/gdk/pubs/smack_rss23ws.pdf}.

\bibitem{busybox} D.~Fortier, T.~Adamson, T.~Hellebrekers, T.~LaScala, K.~Ennin, M.~Murray, A.~Kolobov, and G.~Mullins. Benchmarking affordance generalization with BusyBox. arXiv:2602.05441, 2026.

\bibitem{waveshare} Waveshare. Bus Servo Adapter (A): product documentation. \url{https://docs.waveshare.com/Bus_Servo_Adapter_A}.

\end{thebibliography}
\end{document}